# A New Fuzzy Local Regression Model for Multivariate Electricity Load Forecasting Across Multiple Horizons

Shafqat Iqbal[1,2*]

[1]University of Nova Gorica, Vipavska cesta 13, 5000 Nova Gorica, Slovenia,
[2]IZUM- Institute of Information Science, Prešernova ulica 17, 2000 Maribor, Slovenia

**Abstract.** Hourly electricity-load forecasting requires recent demand, recurring calendar structure, and external information aligned to forecast issuance. This study develop a new horizon-specific Takagi–Sugeno fuzzy regression with seven antecedent inputs including load lags, weekend features, external predictors (temperature, squared temperature, and lagged wholesale price) for the local ridge regressions. Local ridge regressions are fitted independently with squared-membership weights and combined using unsquared memberships. Three expanding-window folds in 2023 select regularization. A retrospective 2024 evaluation compares the proposed model with 14 individual benchmarks across Belgium, France, Germany, Norway, and Spain at leads of 1, 7, and 22 hours. The proposed model has the lowest mean weekly-naive-relative MAE, 0.36036 versus 0.36102 for ridge, and lower one-hour MAE in every country. Ridge leads on aggregate MSE, RMSE, and QLIKE. Weekly-block paired intervals include zero against original and matched ridge. Conditional errors, predictor-group shifts, and historical–terminal comparisons characterize the lead-dependent behaviour. The one-hour-ahead results motivate further evaluation of fuzzy local regression. Future studies should assess whether the one-hour gains persist and whether the method improves overall forecast accuracy across horizons relative to ridge regression fitted on the same predictors.

## 1 Introduction

Short-term electricity-load forecasting requires a representation of persistent demand, recurring calendar structure, and changes in the relationship between recent observations and future load. These components have different relevance across forecast leads. Recent demand and its direction of change can describe an emerging ramp, whereas longer-lead predictions depend more strongly on the target’s daily and weekly position [1]. Temperature supplies information about heating and cooling demand, although its predictive value depends on weather location and temporal representation [2]. Lagged wholesale prices can describe earlier market conditions because electricity demand and spot prices share cyclical patterns [3]. All such inputs require an explicit availability convention at forecast issuance.

Statistical models represent dependence and seasonality through lagged responses, periodic components, and regression effects. Tree-based and neural models offer more flexible interactions and learned temporal representations [4, 5, 6]. However, comparative accuracy depends on both the estimator and the supplied predictors. If a local model uses a different lag structure or calendar expansion from a global regression, its apparent gain cannot be attributed to localization alone. The relevant question is therefore whether local coefficients improve prediction after a strong multivariate representation has been supplied to both alternatives.

Fuzzy regression provides an interpretable framework for examining this question. A Takagi–Sugeno system associates each rule with a local affine response and combines these responses through graded memberships [7]. Fuzzy $c$-means can estimate the antecedent partition from predictor similarity [8]. Nevertheless, similar predictors need not imply different conditional response functions. Local coefficients may also become unstable when observations have diffused memberships or predictors are strongly correlated. Regularization and a matched pooled comparator are consequently necessary for evaluating the incremental value of fuzzy specialization.

This study specifies a horizon-specific fuzzy rule regression with a compact antecedent and a full consequent design. Seven antecedent inputs describe current load, its latest change, daily phase, weekend status, archived temperature, and lagged price. Each rule independently fits a ridge regression using squared memberships, while unsquared memberships combine the local forecasts. Every consequent receives the same predictors including load, calendar, temperature, and price design. Fuzzy partitioning, local affine regression, and ridge regularization are established methods; the contribution is their specified integration and its controlled empirical assessment.

The evaluation compares the proposed fuzzy model with 14 individual benchmarks for Belgium, France, Germany, Norway, and Spain at leads of 1, 7, and 22 hours. Matched ridge and jointly estimated fuzzy controls examine alternative coefficient structures under the shared design. Accuracy measures, paired temporal-block intervals, difficult-demand subsets, predictor perturbations, and historical–terminal forecast comparisons establish where any advantage occurs. The architecture was developed after inspection of 2024 outcomes, making this a retrospective comparison. The contributions are an explicit separation of antecedent, estimation, and aggregation roles; matched-input assessment of local fitting; and lead-dependent interpretation across complementary losses. Sections 2–4 develop the context, foundations, and methodology. Section 5 presents the implementation and empirical findings, followed by the conclusion.

## 2 Related Work and Methodological Positioning

Statistical approaches in load forecasting combine autoregressive dependence, seasonality, and exogenous regression. Comparative studies established double-seasonal smoothing as a strong benchmark, while additive models allow calendar and temperature effects to enter flexibly [1, 9]. Ridge and elastic-net regression stabilize estimation when lagged loads and seasonal predictors contain overlapping information [10, 11]. Tree-based methods learn nonlinear interactions, and recurrent networks encode ordered input histories [4, 5, 6]. Their different input representations make a broad ranking complementary to a comparison using an identical consequent matrix.

Fuzzy time-series methods predict from graded demand states and their relationships [12]. Takagi–Sugeno models instead associate each rule with a continuous local function [7]. Independent weighted consequent estimation and membership-weighted aggregation are established identification procedures [13], and ridge penalties can stabilize fuzzy consequent coefficients [14]. Niu and colleagues combine fuzzy $c$-means with locally weighted linear regression and a nearest-neighbor constraint [15]. Such work motivates local estimation but does not guarantee an improvement over a well-specified pooled model.

Forecast-time alignment is equally important. A weather forecast may be valid at the future load target if issued before the origin, whereas a retrospective reanalysis uses subsequently reconstructed conditions. Price availability depends on the publication and delivery interval. Forecast evaluation must therefore specify the information set and score methods on common targets [16]. Equal data categories alone do not ensure equal lag structures or transformations.

The present research gap concerns the incremental value of independently estimated fuzzy rules after matching the consequent representation. Pooled ridge provides the global reference, while a jointly estimated fuzzy control examines a related information-sharing specification. Comparative evidence also depends on the loss: absolute and squared errors emphasize different failures, and scaling permits cross-country aggregation [17]. Temporal block resampling accommodates serial dependence in paired loss differences [18, 19]. Together, these considerations connect the proposed architecture to a controlled, loss-specific evaluation rather than an assumption of universal fuzzy superiority.

# 3 Mathematical Foundations

Let $Y_t$ be a response observed at time $t$, and let $\mathcal{F}_t$ contain information available at issuance. A horizon-specific predictor has the form $\hat{Y}_{t+h|t} = f_h(x_{t,h})$, where $x_{t,h}$ is $\mathcal{F}_t$-measurable. A fitting cutoff $T$ admits only pairs with $t + h \leq T$. This restriction applies to the response as well as to predictor transformations estimated within each training window.

For antecedent vectors $z_t$, fuzzy $c$-means estimates centers $c_j$ and memberships $u_{tj}$ by minimizing [8]

$$J_m = \sum_t \sum_{j=1}^{K} u_{tj}^m \parallel z_t - c_j \parallel_2^2, \quad u_{tj} \geq 0, \quad \sum_j u_{tj} = 1, \quad m > 1. \tag{1}$$

Membership describes predictor similarity. First-order Takagi–Sugeno inference attaches an affine consequent $g_j(x) = q^\top \theta_j$, with $q = (1, x^\top)^\top$, to each rule and forms $f_h(x, z) = \sum_j u_j(z) g_j(x)$ [7, 13]. The aggregate lies between the local predictions, which can extrapolate beyond the training response range.

Weighted ridge estimation stabilizes these consequents under correlated predictors. With $W = \mathrm{diag}(w_t)$, $s_w = \sum_t w_t > 0$, and $D = \mathrm{diag}(0,1,\ldots,1)$, its criterion is $\parallel W^{1/2}(y - Q\theta) \parallel_2^2 / s_w + \lambda \theta^\top D \theta$. The intercept is unpenalized. For $\lambda > 0$, the penalized Gram matrix is positive definite when the intercept column is present, giving a unique solution despite redundant predictors [10]. These established constructions supply the partition, response function, and estimator used in the proposed specification.

# 4 Proposed Methodology

This study developed a separate fuzzy local regression for each country and forecast horizon. Figure 1 links predictor construction, rule estimation, and forecast aggregation to chronological validation and the two forecast exercises.

## 4.1 Phase 1: Information alignment and predictor construction

This study aligned origin-available predictors with the target hour and used only origin–target pairs with sufficient lag history and targets observed by the fitting cutoff. The standardized design provides seven antecedent predictors and 211 consequent predictors (Section 5.1).

For every eligible training window, standardize each predictor with its training mean and standard deviation. A scale below $10^{-10}$ is replaced by one. The same fitted transformation is applied to validation and later inputs. Select the antecedent coordinates from this standardized design.

## 4.2 Phase 2: Fuzzy partition estimation and rule activation

At this stage, fitted fuzzy $c$-means with $m = 2$, seed 1729, and at most 130 iterations. Given fitted centers, activate rule $j$ using

$$u_j(z) = \frac{[\max\{\|z-c_j\|_2^2, 10^{-12}\}]^{-1}}{\sum_{\ell=1}^{K}[\max\{\|z-c_\ell\|_2^2, 10^{-12}\}]^{-1}}. \tag{2}$$

The floor ensures finite weights. Fitted centers assign later memberships without re-estimating the partition.

## 4.3 Phase 3: Independent regularized consequent estimation

Let $q_t = (1, \tilde{x}_{t,h}^{\top})^{\top}$ include the standardized full design and let $\overline{Y}$ be the training mean of the response. Rule $j$ uses weights $w_{tj} = u_j(z_{t,h})^2$ and independently estimates

$$\hat{\theta}_j = \underset{\theta}{\operatorname{argmin}} \left\{ \frac{\sum_t w_{tj}(Y_{t+h}-\overline{Y}-q_t^{\top}\theta)^2}{\sum_t w_{tj}} + \lambda\theta^{\top}D\theta \right\}. \tag{3}$$

Cholesky decomposition solves the penalized normal equations. Weight normalization preserves scale invariance; squaring the memberships concentrates local estimation.

## 4.4 Phase 4: Forecast aggregation and chronological selection

At this stage, model combines the local forecasts using the original membership grades:

$$\hat{Y}_{t+h|t} = \overline{Y} + \sum_{j=1}^{K} u_j(z_{t,h}) q_t^{\top}\hat{\theta}_j. \tag{4}$$

Squared memberships weight the independent rule fits in Eq. (3). Unsquared memberships combine their predictions in Eq. (4).

The ridge penalty was selected by minimizing the equally weighted average of the mean absolute errors (MAEs) across the three chronological validation folds. The model was refitted using data through December 2023. Its fitted parameters were held fixed throughout the 2024 evaluation, while the inputs were updated at each forecast origin. For the terminal forecasts, the model was refitted through the final observed origin using the same settings selected during validation.

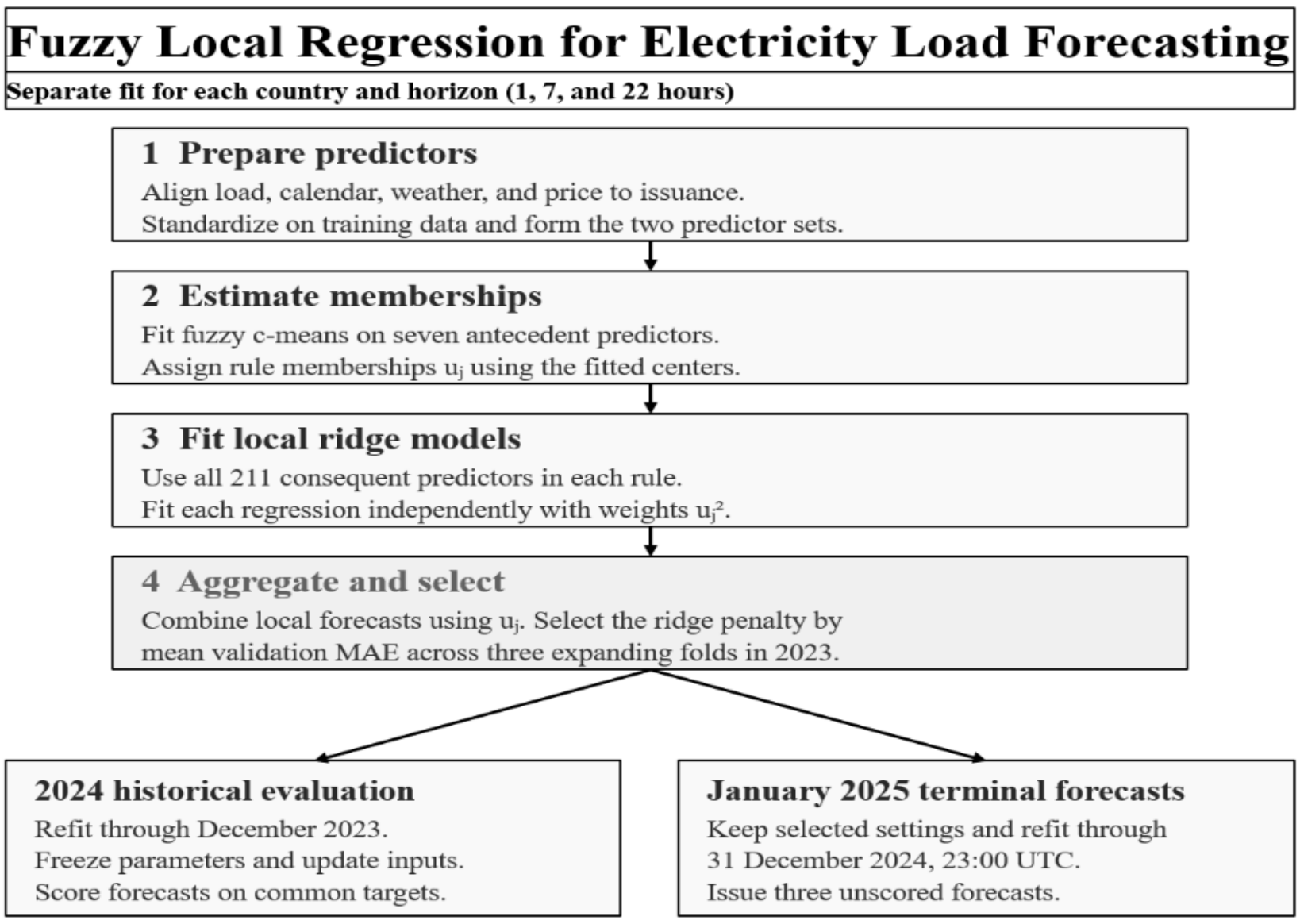

Fig. 1. Four-phase construction and evaluation of the proposed fuzzy model. The historical and terminal branches use distinct fitting cutoffs.

# 5 Implementation Results and Discussion

## 5.1 Data and experimental design

The analysis covers 17,544 hourly national electricity load observations per country for Belgium, France, Germany, Norway, and Spain during 2023–2024. The series were indexed by elapsed hours in UTC. Calendar predictors for each target hour were derived using Europe/Brussels local time. The analysis assumes that the latest load measurement was available at forecast issuance.

Each local ridge regression used the same 211 predictors, comprising 17 load lags measured from the forecast origin, nine features covering target-aligned load references, load summaries, changes, and weekend status, 14 harmonic terms, 168 hour-of-week indicators, and three external predictors (temperature, squared temperature, and lagged wholesale price). Rule memberships were estimated from seven inputs: current load, the latest hourly change in load, daily sine and cosine terms, weekend status, forecast temperature, and lagged wholesale price.

The temperature inputs came from archived GFS two-metre forecasts for locations near each national capital. The forecasts were valid at the target hour, and their nominal 48-hour issue lead placed them before all load forecast origins. Nominal issue times were used because receipt logs were unavailable. A 516-hour gap in the weather archive was filled recursively using the value at the same UTC hour on the preceding day. The price predictor was Ember’s national day-ahead wholesale price for the delivery hour t-168, where $t$ is the forecast origin.

The three expanding training windows ended in September, October, and November 2023. Each window was followed by a one-month validation period. The local ridge penalty was selected from $\{0.0003,0.003,0.03\}$ by minimizing the equally weighted average of the validation MAEs across the three folds. The rule counts selected for the compact design in 2023 were held fixed at eight rules for 13 of the 15 country–horizon combinations, five for one combination, and three for the remaining combination. The 2024 evaluation covered 8,784, 8,778, and 8,763 targets per country at horizons of 1, 7, and 22 hours, respectively. The comparison is retrospective because the 2024 outcomes informed model development.

The fourteen individual benchmarks are persistence, daily naive, weekly naive, HAR OLS, harmonic regression, GAM, ridge, elastic net, random forest, XGBoost, MLP, LSTM, temporal CNN, and hard fuzzy logical relationships. All benchmarks were scored on common targets within each country–horizon combination. A separately tuned matched ridge regression used the same 211 predictors as the local regressions. A jointly estimated fuzzy control combined common coefficients with penalized rule-specific deviations for selected predictors. This comparison therefore reflects both how the rules share information during estimation and which coefficients can vary across rules.

## 5.2 Accuracy measures and principal comparison

For errors $e_i = Y_i - \hat{Y}_i$, MAE is the mean of $|e_i|$, MSE the mean of $e_i^2$, and RMSE its square root. MAE and RMSE are in MW. QLIKE is the mean of $r_i - \log r_i - 1$, where $r_i = Y_i/\hat{Y}_i > 0$ [20]. A common positive support is used for all methods; one nonpositive Spanish GAM prediction is excluded from QLIKE alone. Each country–lead loss is divided by its weekly-naive loss, then the fifteen ratios are averaged with equal weights [17].

Table 1 compares all fifteen methods. The proposed fuzzy model’s relative MAE is 0.36036, compared with 0.36102 for ridge, an improvement of approximately 0.18%. Ridge has the lowest aggregate MSE, RMSE, and QLIKE. The MAE ordering therefore does not establish a common winner across losses.

Table 1. 2024 accuracy averaged over 15 country–lead cells. Each loss is scaled by the loss of weekly naive in the corresponding cell.

| Model | Rel. MAE | Rel. MSE | Rel. RMSE | Rel. QLIKE |
| --- | --- | --- | --- | --- |
| Proposed fuzzy model | 0.36036 | 0.15949 | 0.36080 | 0.16473 |
| Ridge | 0.36102 | 0.15764 | 0.36024 | 0.16381 |
| Elastic net | 0.36107 | 0.15985 | 0.36224 | 0.16514 |
| Temporal CNN | 0.38445 | 0.16498 | 0.37140 | 0.16940 |
| LSTM | 0.38527 | 0.16401 | 0.37192 | 0.16807 |
| MLP | 0.39103 | 0.16793 | 0.37821 | 0.17232 |
| XGBoost | 0.43084 | 0.23192 | 0.44152 | 0.22542 |
| Random forest | 0.43547 | 0.21489 | 0.44598 | 0.20845 |
| Harmonic regression | 0.50745 | 0.25826 | 0.47203 | 0.26787 |
| GAM | 0.51086 | 0.26528 | 0.47531 | 0.27330 |
| Weekly naive | 1.00000 | 1.00000 | 1.00000 | 1.00000 |
| Daily naive | 1.08747 | 1.24306 | 1.06078 | 1.34076 |
| HAR OLS | 1.28450 | 1.37447 | 1.04358 | 1.42676 |
| Persistence | 1.57543 | 2.40946 | 1.31710 | 2.57818 |
| Hard FLR | 1.60678 | 2.36905 | 1.34533 | 2.51066 |

The gain is concentrated at one hour: proposed and ridge relative MAEs are 0.15377 and 0.16435. At seven hours they are 0.41116 and 0.40980; at 22 hours, 0.51615 and 0.50892. The proposed model improves on ridge in nine of fifteen cells, including all five one-hour cases. Figure 2 shows the lead-dependent comparison across all individual methods.

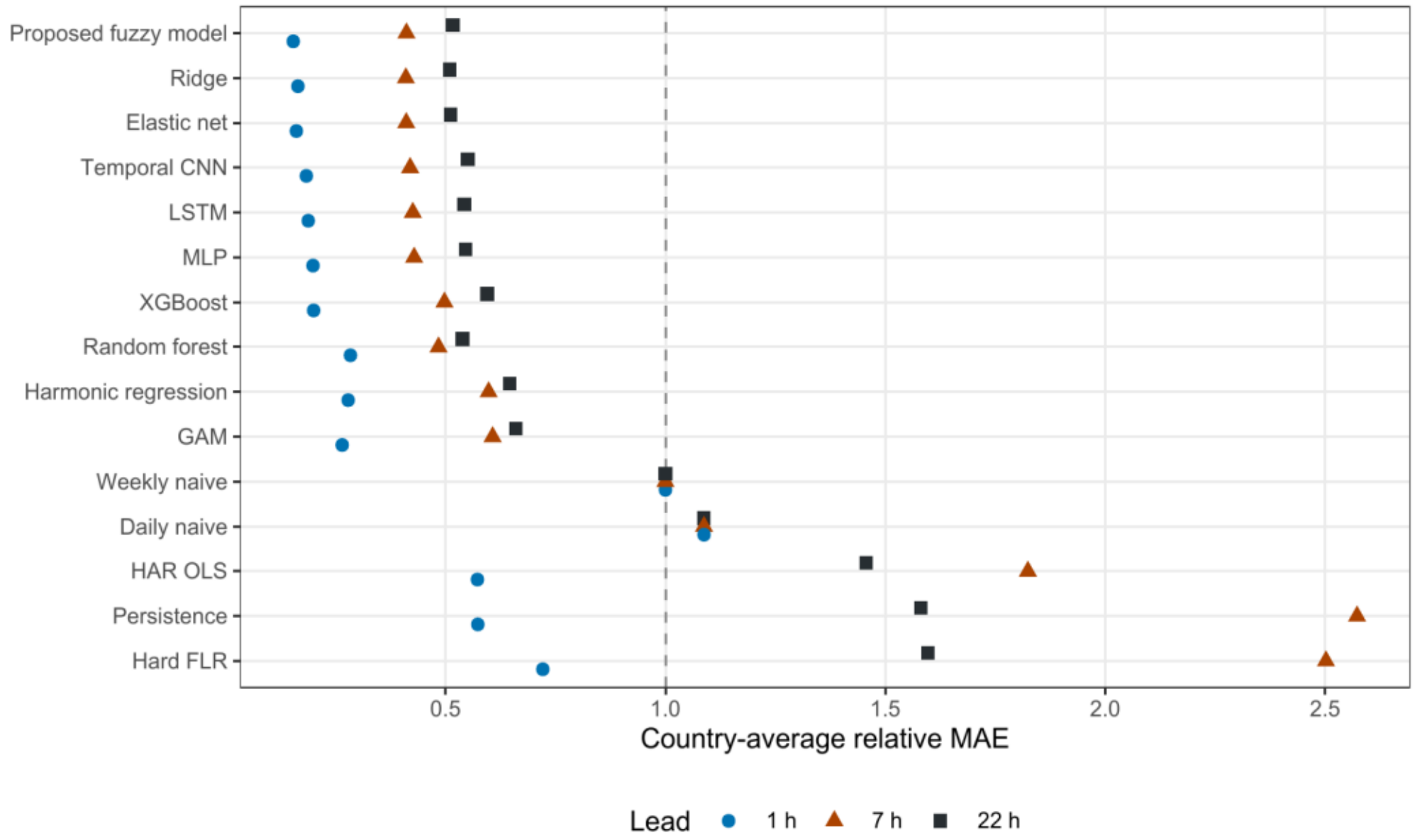

Fig. 2. Country-average weekly-naive-relative MAE by lead for the proposed fuzzy model and all fourteen individual benchmarks.

## 5.3 Matched estimation and dependence-aware comparison

The earlier compact nonlinear fuzzy model scored 0.45731. The full-predictor specification scores 0.36036, but that change combines a richer design and retuned fitting. It does not isolate one added variable. The matched ridge score is 0.36079 and jointly fitted fuzzy score 0.36058 (Table 2). Once the predictor design is shared, the remaining differences are much smaller.

Table 2. Matched-input and model-development diagnostics. The matched ridge and jointly fitted rules are diagnostic variants.

| Model | Rel. MAE | Rel. MSE | Rel. RMSE | Rel. QLIKE |
| --- | --- | --- | --- | --- |
| Proposed fuzzy model | 0.36036 | 0.15949 | 0.36080 | 0.16473 |
| Pooled fuzzy | 0.36058 | 0.15998 | 0.36148 | 0.16537 |
| Matched ridge | 0.36079 | 0.16017 | 0.36173 | 0.16557 |
| Ridge | 0.36102 | 0.15764 | 0.36024 | 0.16381 |
| Nonlinear fuzzy | 0.45731 | 0.22933 | 0.43695 | 0.23561 |

Paired comparisons intersect targets across countries and leads, divide absolute-loss differences by the corresponding full-window weekly-naive MAE, and average cells at each timestamp. Two thousand synchronized 168-hour moving-block draws preserve local serial dependence and shared disturbances [18, 19]. The proposed-minus-ridge difference is $-0.00059$, with a pointwise 95% interval $[-0.00283,0.00260]$. Against matched ridge it is $-0.00044$, with interval $[-0.00101,0.00007]$. Both span zero. These intervals condition on saved forecasts and do not account for refitting or prior architectural search.

The proposed model improves one-hour MAE from 102.4 to 100.3 MW in Belgium, 429.8 to 400.8 in Germany, 200.3 to 186.7 in Spain, 381.9 to 328.3 in France, and 140.5 to 130.4 in Norway. Longer-lead differences vary by country. Conditional validation also provides no general preference for independent localization: the proposed-to-matched-ridge mean fold-MAE ratio is 1.00029 after penalty selection. Removing the filled-weather interval preserves the proposed/ridge relative-MAE order, at 0.36840/0.37088. Excluding the unusually low Spanish load observation gives 0.36020/0.36087. These are sensitivity checks on scored targets with unchanged forecasts.

## 5.4 Historical and terminal forecasts

Figure 3 places historical predictions and terminal forecasts on shared axes for every country and lead. The final observed origin is 31 December 2024 at 23:00 UTC. Terminal refitting uses all completed targets through that hour with the development settings frozen. The terminal forecasts target 00:00, 06:00, and 21:00 UTC on 1 January 2025, corresponding to horizons of 1, 7, and 22 hours, respectively. These unscored forecasts illustrate how the models’ predictions differ when issued from the same forecast origin. The France detail in Figure 4 separates the last four observed days from the future points. Historical predictions use the fixed 2023 fit; terminal points use the final refit. For France, the proposed terminal forecasts are 62,901, 63,760, and 63,821 MW, compared with ridge’s 62,613, 63,813, and 63,671 MW. The points represent different forecast leads rather than a continuous 22-hour trajectory. Their cross-model spread is not a predictive interval.

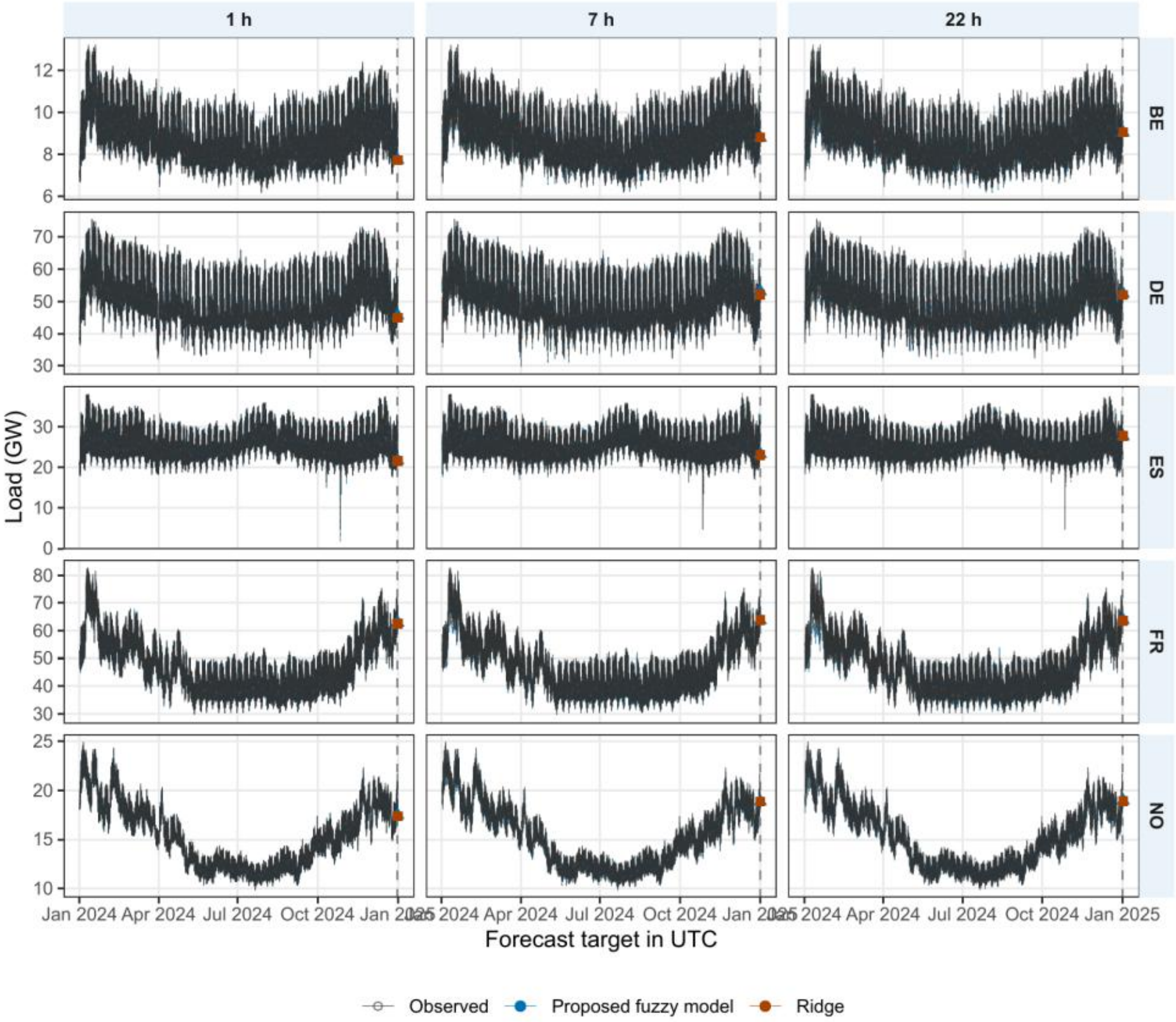

Fig. 3. Full-window historical and terminal forecasts for all five countries and three leads. The boundary marks the last observed origin; terminal points are unscored.

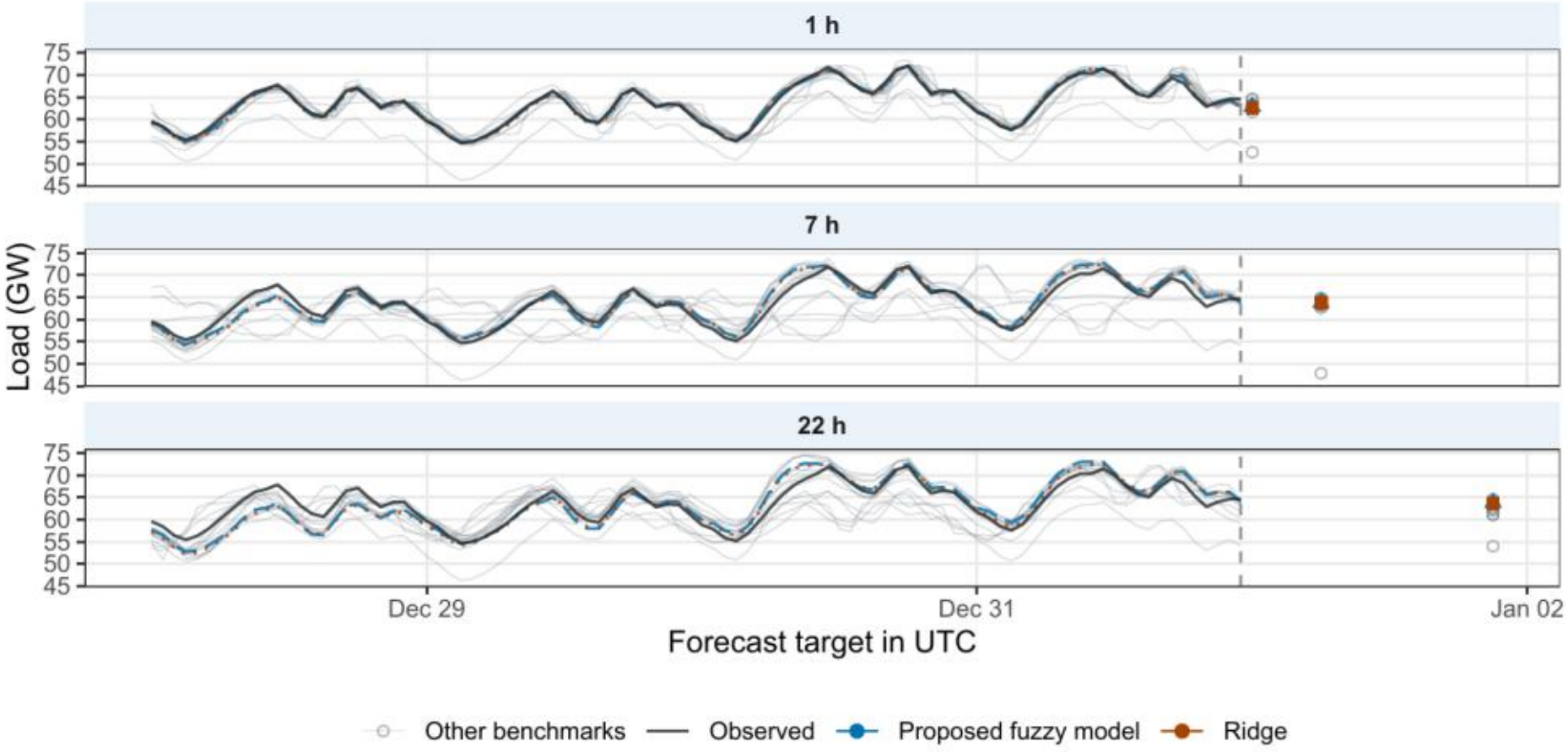

Fig. 4. Historical detail and terminal model forecasts for France. Blue identifies the proposed fuzzy model; gray denotes other benchmarks apart from ridge.

## 5.5 Conditional errors and reliance on predictor groups

Fixed-prediction diagnostics locate conditions under which the aggregate ranking changes. The proposed model has lower relative MAE than ridge on weekdays (0.35618 versus 0.35757), but higher error on weekends (0.38169 versus 0.38016). Country-specific cold and hot thresholds use 2023 archived temperatures before the outage. Proposed/ridge scores are 0.33523/0.34130 in cold hours and 0.40191/0.40288 in hot hours. These strata compare the existing joint-input models and do not estimate the isolated value of weather.

Realized extreme events are defined with 2023 thresholds: lower/upper 5% load tails and origin-to-target absolute ramps above or equal to the country–lead 95th percentile. The proposed model ranks first at one hour for high load and large ramps, but fifth and fourth, respectively, at 22 hours (Table 3). At 22 hours it underpredicts high-load targets on average in all five countries. Selection on realized extremes can itself induce signed-error patterns, so these scores are retrospective diagnostics rather than a forecast-time routing rule.

Table 3. Mean event MAE scaled by the 2023 load standard deviation. Events are evaluated on the common target set for all methods at each country and lead.

| Event | Lead | Proposed | Rank | Best MAE | Best method |
| --- | --- | --- | --- | --- | --- |
| Low load | 1 h | 0.0504 | 2 | 0.0464 | XGBoost |
| | 7 h | 0.1189 | 7 | 0.1106 | LSTM |
| | 22 h | 0.1286 | 7 | 0.1169 | MLP |
| High load | 1 h | 0.0573 | 1 | 0.0573 | Proposed |
| | 7 h | 0.2238 | 3 | 0.2094 | Ridge |
| | 22 h | 0.3219 | 5 | 0.2965 | Ridge |
| Large ramp | 1 h | 0.0701 | 1 | 0.0701 | Proposed |
| | 7 h | 0.1897 | 5 | 0.1845 | Temporal CNN |
| | 22 h | 0.3035 | 4 | 0.2925 | LSTM |

Predictor reliance is assessed by jointly shifting columns within each of five disjoint groups while retaining responses and fitted coefficients. Six circular shifts of 25, 49, 73, 121, 169, and 337 hourly rows disrupt alignment with the target. Table 4 averages the resulting MAE change, divided by weekly-naive MAE, over shifts and countries. Origin history matters most at one hour; target calendar matters most at 22 hours. Temperature sensitivity rises with lead, and price sensitivity is small. Shifts can create atypical predictor combinations. They measure fitted-model reliance rather than causal effects or the performance of models retrained without a group.

Table 4. 2024 increase in weekly-naive-relative MAE after shifting each group. Results average six shifts and five countries.

| Perturbed input block | 1 h | 7 h | 22 h |
| --- | --- | --- | --- |
| Origin history | 1.09493 | 0.51285 | 0.27326 |
| Seasonal references | 0.35846 | 0.37506 | 0.19082 |
| Target calendar | 0.07347 | 0.35642 | 0.62370 |
| Temperature | 0.00165 | 0.02327 | 0.04548 |
| Lagged price | -0.00007 | 0.00027 | 0.00007 |

A Fourier diagnostic on 8,760 common consecutive 2024 targets finds that periods of at most 24 hours account for 87.8%, 43.9%, and 16.1% of the proposed model’s demeaned error variance at the three leads. These are within-series variance shares, not relative accuracy. The short-lead gain is consistent with local fitting benefiting from current load dynamics; this mechanism remains a hypothesis. At longer leads, target phase and seasonal structure become more influential in the perturbation diagnostic.

The single evaluation year, retrospective architecture search, capital-city weather proxies, nominal issue metadata, archive outage, and assumed load publication timing limit operational interpretation. Point-forecast error does not establish reserve-cost, dispatch, or emissions benefits. Future evaluation should use a later chronological interval with traceable input publication times and geographically representative weather.

## 6 Conclusion

The proposed fuzzy model separates a seven-variable antecedent from a 211-column consequent design and distinguishes squared-membership estimation weights from forecast aggregation weights. Across five countries and three forecast leads, its mean weekly-naive-relative MAE was 0.36036, compared with 0.36102 for the original ridge benchmark. Its advantage was concentrated at one hour, where MAE was lower in every country. Ridge performed better at seven and 22 hours and led the aggregate MSE, RMSE, and QLIKE comparisons.

The synchronized weekly-block intervals included zero for the proposed model’s paired MAE differences against both original and matched ridge. Accordingly, the first-place MAE score describes this evaluated sample and loss, with uncertain persistence beyond it. Matched-input differences were much smaller than the improvement associated with expanding the earlier fuzzy design, emphasizing the importance of the predictor representation before attributing gains to local estimation.

The analysis evaluates prediction rather than causal temperature or price effects. Its retrospective architecture development, single evaluation year, capital-city weather proxies, archive gap, and assumed load availability limit operational interpretation. A later chronological sample with traceable weather issuance and load publication times is needed to test whether the observed short-lead advantage persists.

## References

[1] J. W. Taylor, L. M. de Menezes, P. E. McSharry, Int. J. Forecast. **22**, 1–16 (2006). 10.1016/j.ijforecast.2005.06.006.

[2] T. Hong, P. Wang, L. White, Int. J. Forecast. **31**, 286–295 (2015). 10.1016/j.ijforecast.2014.07.001.

[3] H. Green, N. Kordzakhia, R. Thoplan, Qual. Technol. Quant. Manag. **11**, 151–165 (2014). 10.1080/16843703.2014.11673333.

[4] L. Breiman, Mach. Learn. **45**, 5–32 (2001). 10.1023/A:1010933404324.

[5] T. Chen, C. Guestrin, XGBoost A scalable tree boosting system, in Proc. ACM SIGKDD, 785–794 (2016). 10.1145/2939672.2939785.

[6] S. Hochreiter, J. Schmidhuber, Neural Comput. **9**, 1735–1780 (1997). 10.1162/neco.1997.9.8.1735.

[7] T. Takagi, M. Sugeno, IEEE Trans. Syst. Man Cybern. **SMC-15**, 116–132 (1985). 10.1109/TSMC.1985.6313399.

[8] J. C. Bezdek, R. Ehrlich, W. Full, Comput. Geosci. **10**, 191–203 (1984). 10.1016/0098-3004(84)90020-7.

[9] S. Fan, R. J. Hyndman, IEEE Trans. Power Syst. **27**, 134–141 (2012). 10.1109/TPWRS.2011.2162082.

[10] A. E. Hoerl, R. W. Kennard, Technometrics **12**, 55–67 (1970). 10.1080/00401706.1970.10488634.

[11] H. Zou, T. Hastie, J. R. Stat. Soc. B **67**, 301–320 (2005). 10.1111/j.1467-9868.2005.00503.x.

[12] Q. Song, B. S. Chissom, Fuzzy Sets Syst. **54**, 269–277 (1993). 10.1016/0165-0114(93)90372-O.

[13] A. Kroll, S. Soldan, IFAC Proc. Vol. **44**, 14994–14999 (2011). 10.3182/20110828-6-IT-1002.00266.

[14] E. Lughofer, M. Pratama, Evol. Syst. **13**, 361–386 (2022). 10.1007/s12530-021-09398-x.

[15] S. Niu, Z. Zhang, H. Zhou, X.-B. Chen, Trans. Inst. Meas. Control **47**, 278–290 (2025). 10.1177/01423312241239229.

[16] L. J. Tashman, Int. J. Forecast. **16**, 437–450 (2000). 10.1016/S0169-2070(00)00065-0.

[17] R. J. Hyndman, A. B. Koehler, Int. J. Forecast. **22**, 679–688 (2006). 10.1016/j.ijforecast.2006.03.001.

[18] F. X. Diebold, R. S. Mariano, J. Bus. Econ. Stat. **13**, 253–263 (1995). 10.1080/07350015.1995.10524599.

[19] H. R. Künsch, Ann. Stat. **17**, 1217–1241 (1989). 10.1214/aos/1176347265.

[20] A. J. Patton, J. Econom. **160**, 246–256 (2011). 10.1016/j.jeconom.2010.03.034.